# Instance-Annotated Pseudo-Neuron Image Synthesis via GAN-Diffusion model for Superior Instance Segmentation

Zhenzhen You, Ao Cui, Zhenghao Shi, Xinhong Hei, Nicolas Souedet, and Thierry Delzescaux

***Abstract*—Accurate neuron instance segmentation is critically important in neuroscience. Although deep learning has become the dominant solution, its performance is heavily constrained by the scarcity of large-scale, instance-level annotated datasets, as manual pixel-level annotation is labor-intensive, particularly in densely clustered regions like the dentate gyrus of the hippocampus. To overcome this data bottleneck, we propose a novel two-stage framework leveraging a generative adversarial network (GAN) and a diffusion model (DM) to generate large-scale and diverse pseudo-neuron images with instance-level annotations (*e.g.* neuron centroids). In the first stage, a GAN is employed to generate coarse pseudo-neuron images. We design a centroid loss function to avoid neuron loss from synthetic content images to generated coarse pseudo-neuron images, and introduce a contrastive loss function that compares generated pseudo-neurons with positive and negative samples in feature space to ensure semantic accuracy and morphological realism. In the second stage, a DM refines these coarse images, incorporating a centroid-guided attention module to improve intracellular cavity that could affect segmentation performance. Extensive experiments validate that our generated images maintain precise one-to-one correspondence with the synthetic content images in terms of cell quantity and position, while successfully reproducing texture and morphological features of real neurons. The resulting large-scale and diverse pseudo-neuron dataset can serve either as a standalone training set or as an extension to real neuron dataset for training neuron detection networks. Subsequent neuron instance segmentation, guided by the detected centroids through a competitive region-growing method, shows a significant performance improvement.**

## I. INTRODUCTION

IN biological research fields, cell instance segmentation and counting are fundamental tasks. Numerous deep learning models have been developed to achieve this goal [1], [2], [3], [4], [5]. Although training with large-scale labeled datasets can effectively improve the performance of deep learning models, for neuroscientists, the manual annotation process is not only time-consuming but also prone to subjective bias. This challenge is exacerbated in regions with high neuron density, such as the dentate gyrus of the hippocampus, making pixel-level manual annotation practically impossible.

Given the critical importance of large-scale labeled datasets for enhancing downstream task, we propose to use style transfer learning to acquire cross-domain feature mappings from synthetic content images with instance-level annotations (*e.g.* neuron centroids) to real neuron images. While style transfer techniques [6] have achieved remarkable success on natural image datasets, their application to biological images, especially NeuN-stained neuron images, presents three new challenges.

(1) Content leakage, which refers to the potential loss of content information when performing style transfer. In the context of style transfer in cerebral neuron images, this is manifested as loss or displacement of neurons in the generated pseudo-neuron images. This is highly detrimental to generating pseudo-neuron images, as only when the neuron numbers and positions in the pseudo-neuron images are exactly the same as those in the synthetic content images, can they be guaranteed to have the same and accurate instance-level labels, and then be used to train the neuron detection networks.

(2) Limited morphological diversity. In the domain of style transfer for natural images, the generated images are required to fully preserve the content information derived from the content image. However, in the task of pseudo-neuron generation, the generated images must not only preserve the content information (*e.g.* quantity and position) from content image but also learn various morphological features of neurons from real neuron images. Only in this way can they realistically represent the diversity of neurons across different anatomical regions of the brain.

(3) Intracellular cavity, sometimes exist in real neurons, which are retained during the feature learning and transformation process, leading to possible cavities in the generated pseudo-neurons. These cavities will interfere with subsequent neuron centroid detection tasks, making it difficult to accurately identify the true neuron centroids and affecting the execution of instance segmentation tasks.

To address the challenges mentioned above, we propose a novel GAN-Diffusion framework to generate large-scale and diverse pseudo-neuron images with instance-level centroid annotations. Both qualitative and quantitative evaluations confirm the high quality of the generated images. Further neuron instance segmentation experiments validate that models trained on our pseudo-neuron dataset achieve significantly improved performance, confirming its value as effective training data.

Our contributions are summarized as follows:

(1) We propose a two-stage framework that generates large-scale and diverse pseudo-neuron images with instance-level centroid annotations. This method specifically solves the problems of content leakage, limited morphological diversity, and intracellular cavity, which are critical for producing effective training data.

(2) We design a centroid loss function to address the issues of loss and position shift of the generated pseudo-neurons relative to synthetic cells in the content images.

(3) We develop a centroid-guided attention module which utilizes the centroid information of synthetic cells to assign weighted attention to different regions of the generated pseudo-neurons, guiding the network to pay more attention to the internal features of neurons, thereby effectively improving the intracellular cavity problem.

## II. Related Works

### *A. Style Transfer for Natural Images*

Gays et al. [6] pointed out that deep learning networks have strong representation capabilities and can disentangle content and style representations through hierarchical feature extraction. This pioneering work not only laid the theoretical foundation for style transfer, but also catalyzed a research boom in natural image style transfer [7], [8], [9], [10], [11], [12] becoming a prominent direction in computer vision.

Pix2Pix [13] and CycleGAN [14] are two classical style transfer methods based on GANs. Pix2Pix requires that the training data be paired images in two domains, and this condition is difficult to meet in practical applications. In contrast, CycleGAN does not require strict paired images for training to learn feature mapping from the content-image domain to the style-image domain for unpaired image-to-image translation. AdaAttN [15] innovatively integrated the attention mechanism with the AdaIN [7] function to construct a brand-new attention and normalization module. This module precisely calculates spatial attention scores by learning both shallow features (such as edges, textures, etc.) and deep features (such as semantic information, etc.) of images, effectively reducing the probability of local structural distortion in generated images, thereby ensuring the integrity of the detailed structures in the generated images. StyleDiffusion [16] introduced a new style decoupling loss based on CLIP [17] and achieved image style transfer through a diffusion model [18], [19], [20]. StyleID [21] proposed the initial latent adaptive instance normalization (initial latent AdaIN) method to better control the degree of stylization in generated images. Puff-Net [22], to reduce the computational load when conducting image style transfer based on the Transformer model, removed the decoder of the Transformer model, making the overall code more lightweight. SaMam [23] introduced the local enhancement mechanism and the zigzag scanning mechanism, and used the Mamba [24] module to globally learn the features of style images and content images with low computational complexity.

At present, style transfer in natural image processing is primarily driven by visual enhancement for applications such as artistic style conversion, aesthetic enhancement, and filter effects. In contrast, its application in biological image processing needs to serve more domain-specific objectives which range from tasks requiring the strict preservation of morphological structures in cross modal image generation to those demanding reasonable morphological variations for robust data augmentation in training. This necessitates the development of more controllable and precise style transfer methodologies.

### *B. Style Transfer for Biological Images*

In recent years, a growing body of research has demonstrated the potential of style transfer techniques for addressing various challenges in biological image analysis. Fu et al. [25] proposed a 3D cell image generation method based on the ellipsoid kernel assumption: first, randomly generate ellipsoidal cell nuclei to construct a binary mask, and then train the SpCycleGAN with a spatial network module. Through the spatial constraint loss, the nuclear positions are forced to align to avoid offsets. Wu et al. [26] address the challenge of stain color variation in immunohistochemical NeuN-stained histological images, constructing a dataset with five controlled color variations via nickel concentration adjustment and proposing the use of ReHistoGAN for stain transfer. Zhan et al. [27] developed a multi-stream diffusion framework named MedM2G, injecting dynamic modality interaction parameters into the generation process, supporting three functions: text-to-image generation (semantic control of lesion morphology), image-to-text generation (extracting diagnostic information), and synchronous generation of CT-MRI (multimodal fusion diagnosis). You et al. [28] proposed an unpaired synthetic cell image to pseudo-neuron image generation method. This method adds a centroid-guided branch on the basis of CycleGAN, ensuring that the centroids of the generated pseudo-neuron images are consistent with those of the synthetic images, maintaining the accuracy of the neuron centroid information. Uni-COAL [29] adopted a unified co-modulated alias-free framework for integrated processing of MRI cross-modality synthesis (CMS), super-resolution (SR), and simultaneous CMSR tasks, enabling flexible adaptation to diverse requirements of medical image generation with arbitrary modality and resolution combinations. MedUnifier [30] adopted visual vector quantization technology, using discretization of visual representation to achieve cross-modal semantic alignment for medical image generation, effectively alleviating the distribution differences of different medical images.

Despite progress in style transfer for biological images, the specific challenges of pseudo-neuron generation remain unaddressed, necessitating a dedicated solution.

## III. Method

Let $S$ and $C$ denote the real neuron style dataset and the synthetic content dataset, respectively. Each sample $I_S \in S$ is a real neuron image that provides texture and morphological details, while sample $I_C \in C$ is a synthetic content image that defines the quantity and location of neurons. Both $I_S$ and $I_C$ are three-channel images of spatial size $H \times W$. Our objective is to generate a pseudo-neuron image $I_{SC}$ by integrating the style from $I_S$ with the content information from $I_C$.

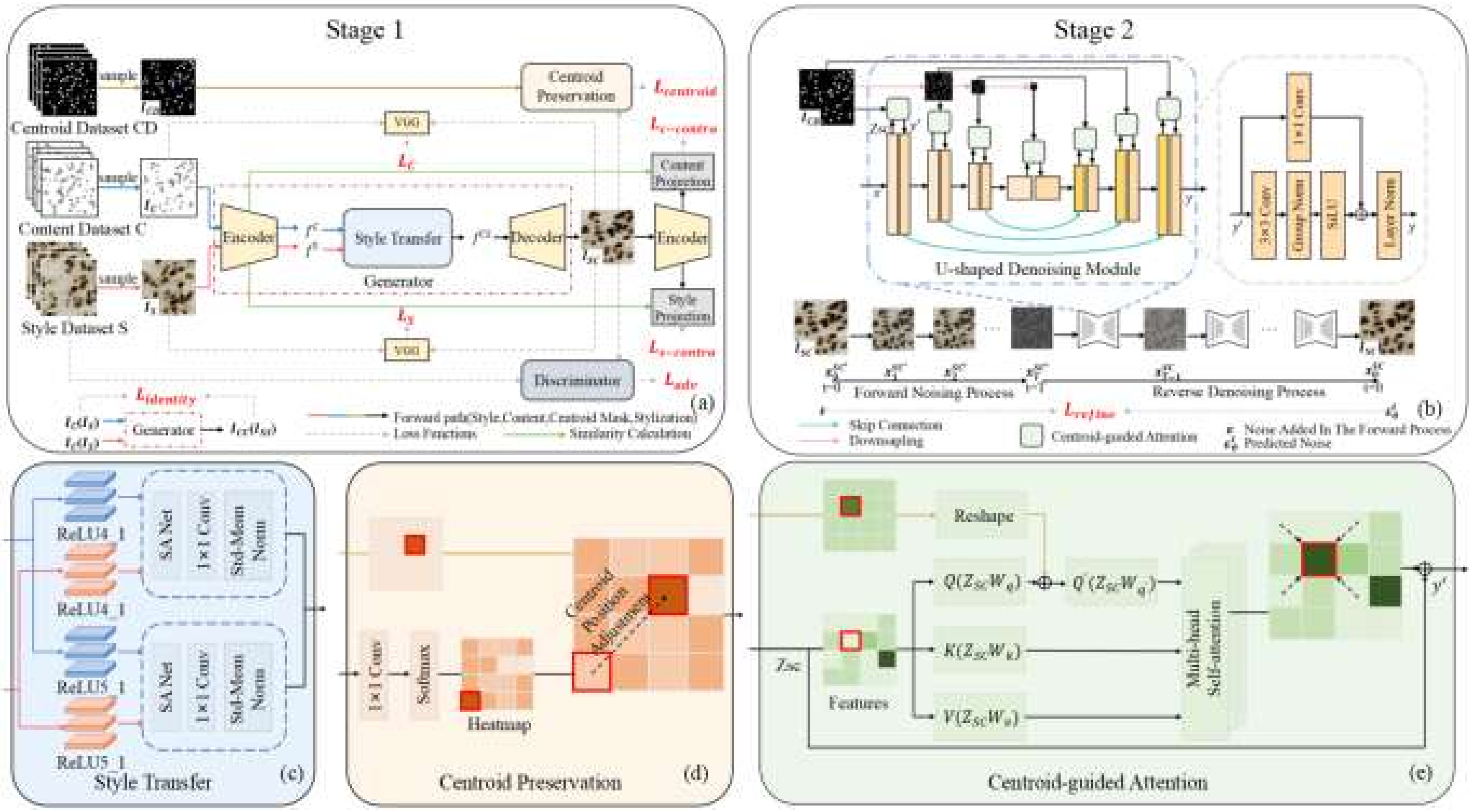

Fig. 1. Overall flowchart. (a) GAN to generate coarse pseudo-neuron images; (b) DM to generate final pseudo-neuron images; (c) Style Transfer for feature information conversion; (d) Centroid Preservation to ensure content consistency (quantity and location) between pseudo-neurons and synthetic cells; (e) Centroid-guided Attention which uses the centroid information to guide the network to focus on the intracellular regions of pseudo-neurons in the generated image. $I_S$ is the real neuron image, $I_C$ is the synthetic content image, $I_{CD}$ is the centroid image of synthetic content image, $I_{SC'}$ is the generated coarse pseudo-neuron image, $I_{SC}$ is the fine-tuned pseudo-neuron image.

As illustrated in Fig. 1, we propose a novel two-stage framework to achieve this goal. The first stage leverages a GAN to generate coarse pseudo-neuron images. Subsequently, in the second stage, these coarse outputs are refined by a diffusion model, which performs detailed image fine-tuning to generate higher-quality pseudo-neuron images.

## *A. Coarse Image Generation*

At this stage, a GAN is employed to generate coarse pseudo-neuron images (Fig. 1a). We feed the real neuron image $I_S$ and the synthetic content image $I_C$ into a network composed of a pretrained VGG-19 encoder [31], style transfer [32], and VGG-19 mirror structure decoder, thereby producing an initial output $I_{SC'}$. In order to solve the challenges of content leakage and limited morphological diversity, we design a centroid preservation module (Fig. 1d) for maintaining content consistency and introduce the aforementioned style transfer module (Fig. 1c) for enhancing feature variation.

### 1) *Centroid preservation*

The generation of pseudo-neuron images aims to provide a dataset with accurate instance-level centroid labels for downstream tasks. Therefore, the primary task is to address the problem of content leakage. This necessitates that the number and positions of neurons in the generated image $I_{SC'}$ closely match those in the corresponding synthetic content image $I_C$.

We input $I_{SC'}$ and the centroid image $I_{CD}$ into the centroid preservation module. Then, the corresponding heatmap $H_{SC'}$ of the image $I_{SC'}$ is generated through a convolution layer and the SoftMax activation function.

$$H_{SC'} = SoftMax(conv_{1 \times 1}(I_{SC'})) \tag{1}$$

where $conv_{1 \times 1}$ indicates a 1×1 convolution operation.

We design a centroid loss function as the average L2 distance between the centroid image $I_{CD}$ and their corresponding local minima in the generated heatmap $H_{SC'}$, defined as follows:

$$D_{distance}^{i} = \sqrt{\left\| x_{I_{CD}}^{i} - x_{H_{SC'}}^{j} \right\|_2 + \left\| y_{I_{CD}}^{i} - y_{H_{SC'}}^{j} \right\|_2} \tag{2}$$

$$L_{centroid} = \sum_{i=1}^{n} D_{distance}^{i} / n \tag{3}$$

where, $i$ and $j$ represents, respectively, the $i^{th}$ and the $j^{th}$ neuron in the image $I_{CD}$ and $H_{SC'}$, neuron $j$ must lie within a 7-pixel radius from neuron $i$, $n$ represents the number of neurons in the synthetic content image, $x_*^{\#}$ and $y_*^{\#}$ represents the $x$- and $y$-coordinates of the centroid of the $\#^{th}$ cell in the image $*$, respectively.

### 2) *Style transfer*

In order to generate diverse pseudo-neurons with texture and diverse morphology that can display real neurons from different anatomical regions, our method incorporates the style transfer module [9]. As shown in Fig. 1(c), the module is built upon the Style Attention Network (SANet) [33], which enables the generated pseudo-neurons to better capture the texture and morphological diversity of real neurons.

## *B. Image Fine-Tuning*

In real neuron images, centroids correspond to the internal regions of neurons. To guide the network's attention to these internal regions, we map the centroids to the pseudo-neuron image $I_{SC'}$ and assign them higher weights. This strategy is designed to enhance feature learning and image generation specifically within the neuron areas, thereby effectively alleviating the issue of intracellular cavities.

Specifically, at this stage, we leverage a diffusion model to refine coarse pseudo-neuron images. The process consists of a forward noising process and a reverse denoising process. The forward process progressively adds noise to the initial image $I_{SC'}$ over $T$ timesteps according to a variance schedule $\{\beta_t\}_{t=1}^{T}$, transforming it into a pure noise image $x_T$. The reverse denoising process is implemented by a U-shaped network, which iteratively recovers the image from $x_T$ back to $x_0$.

The U-shaped network is composed of encoder, bottleneck, and decoder with skip connections. The centroid-guided attention is to guide the network's attention to the internal regions of generated coarse pseudo-neurons.

Given an input feature map $x$, it is first projected into a sequence of tokens $Z_{SC}$.The queries $Q$, the keys $K$ and values $V$ are obtained via standard linear projections.

$$Q = Z_{SC}W_q, K = Z_{SC}W_k, V = Z_{SC}W_v \tag{4}$$

where $W_q$, $W_k$, $W_v \epsilon \mathbb{R}^{\mathrm{Channel} \times \mathrm{d_{head}}}$ are learnable parameters, $d_{head} = Channel/N$ and $N$ represents the number of attention heads.

To guide the model's focus to the internal regions of neurons, the query projection is conditioned on the centroid image $I_{CD}$ where each centroid is represented by a single 1×1 pixel. Each centroid pixel is dilated to a 7×7 window, resulting in an expanded feature map. This map is then projected via a linear transformation to generate the conditioning feature whose channel dimension matches that of the query weight matrix $W_q$. We formally denote this composite operation as $Reshape(\cdot)$. The reshaped query $Q'$ is defined as follows,

$$Q' = Z_{SC}W_{q'} \tag{5}$$

$$W_{q'} = W_q + \alpha Reshape(I_{CD}) \tag{6}$$

where $\alpha$ is a hyperparameter that controls the adjustment rate.

The sum of $Z_{SC}$ and the multi-head self-attention output yields $y'$, which is subsequently transformed into the output feature map $y$ by a series of operations including convolution, normalization, and activation, as detailed in Fig. 1(b).

The reverse denoising process iterates from $t=T$ to $t=0$. At each step $t$, the noisy input $x_t^{SC}$ is fed into the U-shaped network to predict the noise $\varepsilon_\theta^t$ present in $x_t^{\mathrm{SC}}$. This predicted noise $\varepsilon_\theta^t$ is used to directly estimate the clean image $x_0^{SC}$ which then guides the sampling of the less noisy state $x_{t-1}^{SC}$ via the reverse diffusion transition rule. The final output at $t=0$ is obtained as our refined pseudo-neuron image $I_{SC}$.

## *C. Loss Function*

In the stage of coarse image generation, we use a GAN to generate coarse pseudo-neuron images. The adversarial loss [34] is calculated as follows,

$$\begin{aligned} L_{adv} = {} & E_{I_S \sim S}[log(D(I_S))] + E_{I_C \sim C, I_S \sim S}[log(1 - \\ & D(Dec(T(Enc(I_C), Enc(I_S)))))] \end{aligned} \tag{7}$$

where $Enc(\cdot)$ is a pre-trained VGG-19 network used to extract image features, $Dec(\cdot)$ is a VGG-19 mirror structure decoder, $D(\cdot)$ represents the discriminator, and $T(\cdot)$ represents the style transfer.

Furthermore, the generation of pseudo-neuron images requires the integration of style features and content features. Therefore, we need to separately construct a style loss function ($L_S$) and a content loss function ($L_C$), which are defined as follows,

$$L_C = \left\| \psi_{conv4_2}(I_{SC'}) - \psi_{conv4_2}(I_C) \right\|_2 \tag{8}$$

$$\begin{aligned} L_S = {} & \sum_{i=0}^{N_l} \| \mu(\psi_i(I_{SC'})) - \mu(\psi_i(I_S)) \|_2 + \\ & \| \sigma(\psi_i(I_{SC'})) - \sigma(\psi_i(I_S)) \|_2 \end{aligned} \tag{9}$$

where, $\psi_i(\cdot)$ indicates the feature information extracted from the $i^{\mathrm{th}}$ layer in a pretrained VGG-19 and $\psi_{conv4_2}(\cdot)$ indicates the *conv4_2* layer of the pretrained VGG-19. $N_l$ is the number of layers. $\mu(\cdot)$ and $\sigma(\cdot)$ respectively represent the average value and variance of extracted features.

In order to preserve as much as possible, the position and quantity of neurons in the synthetic content image $I_C$, as well as the texture and morphological features of the real neurons in the image $I_S$, we employ two identity loss functions [32]:

$$L_{identity1} = \| I_{CC} - I_C \|_2 + \| I_{SS} - I_S \|_2 \tag{10}$$

$$\begin{aligned} L_{identity2} = {} & \sum_{i=0}^{N_l} \| \psi_i(I_{CC}) - \psi_i(I_C) \|_2 \\ & + \| \psi_i(I_{SS}) - \psi_i(I_S) \|_2 \end{aligned} \tag{11}$$

where, $I_{CC}$ and $I_{SS}$ denote images generated by using the synthetic content image $I_C$ and the real neuron image $I_S$, respectively, as the source for both content and style.

The contrastive loss functions $L_{c-contra}$ and $L_{s-contra}$ are derived from equations 5 and 6 in [9]. Given an even batch size b, we obtain a batch of real neuron images $\{s_1, s_2, \cdots, s_{b/2}, s_1, s_2, \cdots, s_{b/2-1}, s_{b/2}\}$, synthetic content images $\{c_1, c_2, \cdots, c_{b/2}, c_2, c_3, \cdots, c_{b/2}, c_1\}$, and generate corresponding pseudo-neuron images $\{s_1c_1, s_2c_2, \cdots, s_{b/2}c_{b/2}, s_1c_2, s_2c_3, \cdots, s_{b/2-1}c_{b/2}, s_{b/2}c_1\}$. For the content contrastive loss $L_{c-contra}$, each pseudo-neuron image $s_ic_k(1 \leq k \leq b)$ is associated with a positive sample $s_pc_k(p \neq i)$, which shares the same content $c_k$, and negative samples $s_qc_n(q \neq i, n \neq k)$, which have different content information. The style contrastive loss $L_{s-contra}$ is defined symmetrically.

The objective loss function for the coarse image generation stage is:

$$\begin{aligned} L_{coarse} = {} & \lambda_1 L_s + \lambda_2 L_{adv} + \lambda_3 L_c + \lambda_4 L_{identity1} \\ & + \lambda_5 L_{identity2} + \lambda_6 L_{s-contra} \\ & + \lambda_7 L_{c-contra} + \lambda_8 L_{centroid} \end{aligned} \tag{12}$$

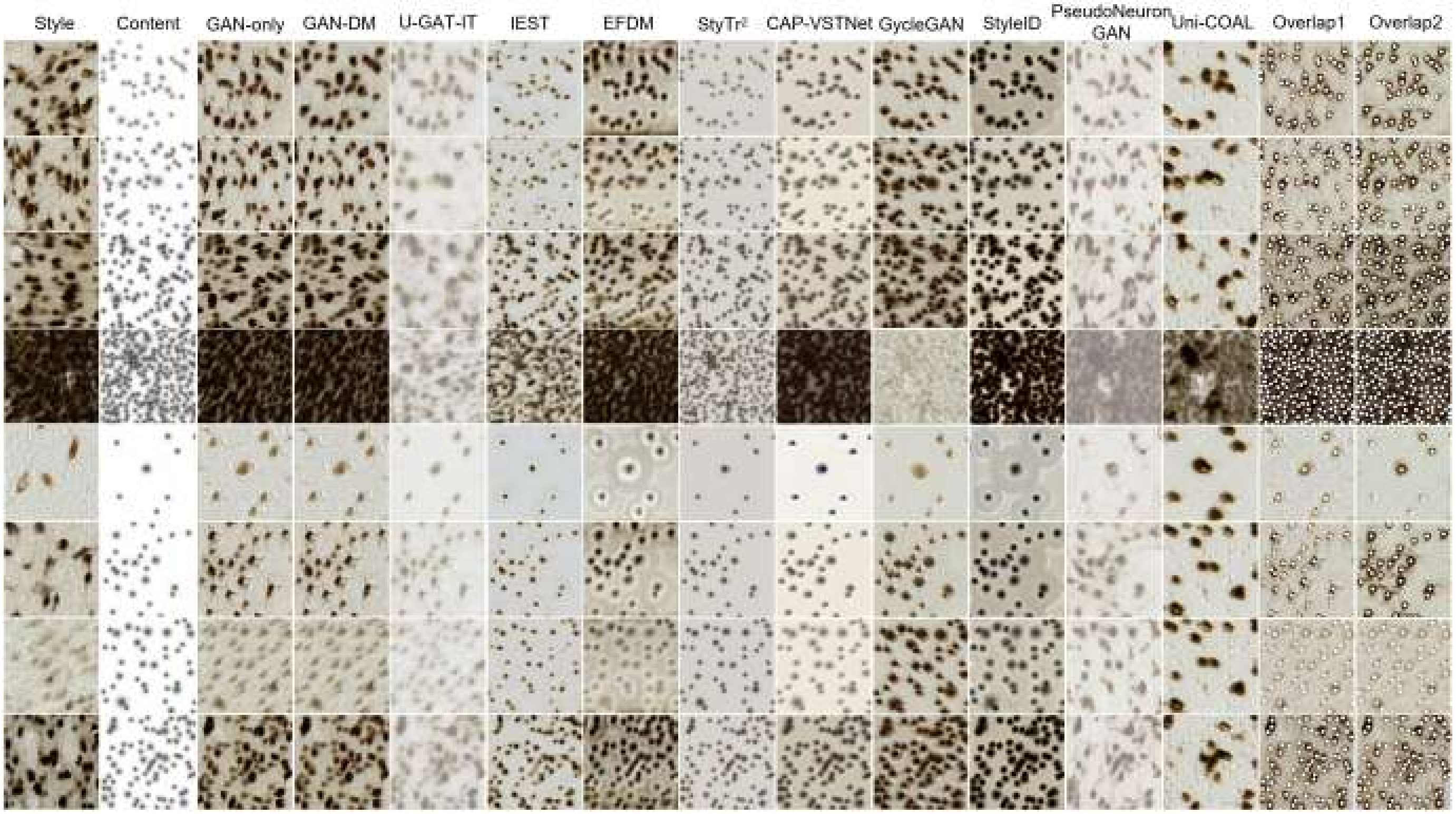

Fig. 2. Generated pseudo-neuron images by applying different models. Images in the first column are from different anatomical regions of the macaque brain. From top to bottom, these regions are claustrum, caudate, cortex, dentate gyrus, globus pallidus, habenula, lateral geniculate, and subiculum. GAN-only and GAN-DM denote the coarse and refined results, respectively. Overlap1 and overlap2 represent the coarse and fine-tuned results that overlap with the synthetic centroids, respectively.

The hyperparameters $\lambda_1$ to $\lambda_8$, which control the weights of each item, are empirically set to the following values: 1, 1, 1, 50, 1, 1, 1, and 20, respectively.

During the image fine-tuning stage, the mean square error loss is used to impose constraints on the predicted noise and the actual noise, defined as follows:

$$L_{refine} = L_{MSE}(pred_noise, noise) \tag{13}$$

# IV. EXPERIMENTS

## *A. Datasets*

1) *Macaque brain dataset:* This work used three NeuN-stained coronal sections (Nos. 81, 91, and 101) from a nine-year-old male cynomolgus macaque. The 40-μm-thick sections were digitized at 0.22 μm/pixel using a whole-slide scanner (Axio Scan.Z1, Zeiss).

2) *Real neuron dataset:* The style image dataset used in this work is the *segmentation dataset* from [35], consisting of 100 neuron images of 512×512 pixels from sections 81 and 101. These images cover 17 major regions of the macaque brain, including: cortex, caudate, claustrum, putamen, hippocampus, subiculum, thalamus, globus pallidus, hypothalamus, habenula, mammillary body, lateral geniculate (LG), periaqueductal gray (PAG), pons, white matter, ventricle and background.

3) *Synthetic dataset:* The content images are synthesized based on neuron characteristics in the macaque brain, such as centroid, radius, and number, as described in [28]. In centroid images, each centroid is a single pixel with a value of 255. For visualization, centroids are enlarged to 10-pixel radius circles.

4) *Downstream validation dataset:* The downstream validation dataset is from the *individualization dataset* in reference [35], comprising 7200 neuron images of 512×512 pixels from section 91, covering all regions of the macaque brain. An expert labeled only neuron centroids as the boundary of highly clustered neurons are difficult to delineate reliably.

## *B. Evaluation Metrics*

We use Peak Signal-to-Noise Ratio (PSNR) [36], Structural Similarity (SSIM) [37], Learned Perceptual Image Patch Similarity (LPIPS) [38] and Hausdorff Shape Similarity (HSS) to quantitatively evaluate the quality of the generated images. PSNR and SSIM measure the structural content similarity between the synthetic content image $I_C$ and the generated pseudo-neuron image $I_{SC}$, while LPIPS measures the style feature similarity between the real neuron image $I_S$ and the generated pseudo-neuron image $I_{SC}$. Notably, to verify that the generated pseudo-neuron image $I_{SC}$ accurately capture the instance segmentation and spatial structure of the real neuron image $I_S$, we adopt the HSS [39] metric for quantitative validation. Specifically, $I_{SC}$ and $I_S$ are first binarized, and their non-zero single-pixel coordinates are then extracted to form skeleton point sets, based on which the Hausdorff distance similarity is calculated.

$$HHS = \begin{cases} 1 - \frac{\max(d_H(P_X,P_Y),d_H(P_Y,P_X))}{\sqrt{H^2+W^2}}, & P_X \neq \emptyset, P_X \neq \emptyset \\ 0, & other \end{cases} \tag{14}$$

where $d_H()$ denotes the one-way Hausdorff distance, $P_X$ and $P_Y$ represent the skeleton point sets of the reference neuron and the target neuron, respectively, H and W denote the height and width of the image, respectively.

In addition, we use $F$ [35] to evaluate neuron instance segmentation performance. Recall ($R$), Precision ($P$), and F-score ($F$) are defined as follows:

$$R = \frac{N_t}{N_e}, P = \frac{N_t}{N_a}, F = 2 \times \frac{P \times R}{P + R} \tag{15}$$

Where $N_t$ is the number of correctly individualized neurons, $N_e$ and $N_a$ are, respectively, the number of neurons annotated by expert and computed by automated method.

### *C. Implementation Details*

We chose Adam as the optimizer. The learning rate for the first stage was set at 10e-4, and for the second stage it was set at 10e-5. The learning rate decay was set at 5×10e-5. Generating the coarse images required 160,000 iterations, and 14 hours for training; generating the final fine-tuned images required 7,000 iterations and 6 hours for training. All experiments were conducted on a computer equipped with an NVIDIA GTX 3090 GPU and 24GB of memory.

### *D. Parameters comparison*

We compared our method with reference methods, such as U-GAT-IT [8], IEST [9], EFDM [10], $StyTr^2$ [11], CAP-VSTNet [12], CycleGAN [13], StyleID [21], PseudoNeuronGAN [28], Uni-COAL [29] in terms of model parameters and inference time, and the results are shown in Table I.

TABLE I
PARAMETERS COMPARISON.

| Model | Parameters(MB) | Inference time(s/750 img) |
| --- | --- | --- |
| U-GAT-IT[8] | 136.12 | **2.83** |
| IEST[9] | 27.92 | 165.97 |
| EFDM[10] | 7.01 | 15.46 |
| $StyTr^2$[11] | 48.60 | 24.22 |
| CAP-VSTNet[12] | **4.09** | 284.17 |
| CycleGAN[13] | 22.76 | 64.48 |
| StyleID[21] | 859.52 | 412.52 |
| PseudoNeuronGAN[28] | 379.81 | 6.70 |
| Uni-COAL[29] | 86.81 | 96.44 |
| GAN-only | 27.99 | 112.45 |
| GAN-DM | 36.40 | 63.36 |

Note: The values in bold indicate the best value and those in italic indicate the second-best value.

### *E. Qualitative Comparison*

We further evaluate the visual quality of images generated by the proposed framework, including both the first stage (GAN-only) and the full pipeline (GAN-DM), against the same set of reference methods listed in Table I. Fig. 2 displays the visual results. The first column shows real neuron images from different anatomical regions in the macaque brain. We observe that $StyTr^2$, EFDM, CAP-VSTNet, and StyleID render the synthetic content images to some extent, the generated pseudo-neuron images fail to capture the texture features of real neurons. The pseudo-neurons generated by using U-GAT-IT, IEST, and PseudoNeuronGAN learn certain morphological information. However, there is a loss of neurons in the region of DG and the intensity distribution of generated pseudo-neurons by using U-GAT-IT is inconsistent compared to real neurons. For IEST, it is difficult to learn the characteristics of large-sized neurons. For PseudoNeuronGAN, the generated pseudo-neurons exhibit a color bias relative to real neurons. Uni-COAL exhibits weak feature learning ability for some neurons in most regions and fails to effectively capture the characteristics of real neurons. In contrast, the pseudo-neuron images generated by our method reduce neuron loss and are more similar to real neurons in terms of style features. Our method effectively addresses the problems of content leakage, low morphologically diversity, and intracellular cavity creation.

### *F. Quantitative Comparison*

SSIM, PSNR, LPIPS and HSS are used to evaluate the quality of the generated pseudo-neuron images. According to Table II, our proposed GAN-DM model achieves the third-best LPIPS score, only after GAN-only and pseudoNeuronGAN, while remaining very close to the top-performing methods. This demonstrates that the generated pseudo-neurons still preserve the stylistic characteristics of real neurons to a large extent. Furthermore, GAN-DM attains the second-best SSIM value and the best PSNR value, which indicates that the generated pseudo-neuron images exhibit almost no neuron loss. More importantly, GAN-DM and GAN-only achieve the first and second-best HSS scores, respectively. This superior performance can be attributed to our model's design, which intentionally introduces morphological diversity. This allows the generated pseudo-neuron images to more accurately represent the morphological features of neurons across different anatomical brain regions. Although $StyTr^2$ obtains the best SSIM value, it completely ignores the morphology and texture information of real neurons (Fig. 2). Combined with the results in the last two columns of Fig. 2, the centroids of the synthetic content images correspond almost one-to-one with the pseudo-neurons, fully indicating that the pseudo-neuron dataset preserves the features of real neurons and has the correct centroid labels, which can be used for subsequent downstream tasks, such as neuron detection.

TABLE II
RESULTS BY APPLYING DIFFERENT DEEP LEARNING MODELS.

| Model | SSIM ↑ | PSNR ↑ | LPIPS ↓ | HSS ↑ |
| --- | --- | --- | --- | --- |
| U-GAT-IT [8] | 0.6189 | 11.6799 | 0.1320 | 0.7903 |
| IEST [9] | 0.5419 | 13.5367 | 0.2105 | 0.8722 |
| EFDM [10] | 0.4382 | 8.9300 | 0.1757 | 0.8740 |
| $StyTr^2$ [11] | **0.8246** | 15.8568 | 0.1614 | 0.8608 |
| CAP-VSTNet [12] | 0.4687 | 8.5909 | 0.2061 | 0.8454 |
| CycleGAN[13] | 0.4769 | 10.8787 | 0.1712 | 0.9095 |
| StyleID [21] | 0.4514 | 10.4634 | 0.1783 | 0.8430 |
| PseudoNeuronGAN[28] | 0.5896 | *17.3528* | *0.0997* | 0.9296 |
| Uni-COAL[29] | 0.3150 | 11.1828 | 0.1498 | 0.8467 |
| GAN-only | 0.6393 | 17.2780 | **0.0985** | *0.9621* |
| GAN-DM | *0.6634* | **17.4278** | 0.0999 | **0.9629** |

Note: The values in bold indicate the best value and those in italic indicate the second-best value.

### *G. Ablation Studies*

In this section, we present the results of ablation studies from the perspectives of the centroid preservation module, and the centroid-guided attention module.

*1) Centroid preservation module:* To prove the effectiveness of the centroid preservation module (CP), we compared the experimental results with and without the use of the centroid preservation module. The results are shown in Table III. Furthermore, in order to verify that using a receptive field dilated to a 7×7 window in the centroid preservation module can most effectively extract the feature information of neurons, we also compared the experimental results of different sizes of window in the centroid preservation module. The results are shown in Table IV.

TABLE III
ABLATION STUDY ON CENTROID PRESERVATION(CP) MODULE.

| Module | SSIM ↑ | PSNR ↑ | LPIPS ↓ | HSS ↑ |
| --- | --- | --- | --- | --- |
| w CP | **0.6393** | **17.2780** | **0.0985** | **0.9621** |
| w/o CP | 0.6027 | 17.2421 | 0.1028 | 0.9600 |

TABLE IV
STUDY ON N-PIXEL CENTROID MATCHING.

| Distance | SSIM ↑ | PSNR ↑ | LPIPS ↓ | HSS ↑ |
| --- | --- | --- | --- | --- |
| 5 pixels | 0.6013 | 17.1320 | 0.1003 | 0.9573 |
| 7 pixels | **0.6397** | **17.2780** | **0.0985** | **0.9621** |
| 10 pixels | 0.6125 | 17.2192 | 0.1006 | 0.9548 |

*2) Centroid-guided attention module:* We compared the experimental results with and without the use of the centroid-guided attention module (CGA). The results are shown in Table V, verifying that the centroid-guided attention module can effectively improve the performance of metrics SSIM, PSNR and HSS.

TABLE V
ABLATION STUDY ON CENTROID-GUIDED ATTENTION (CGA) MODULE.

| Module | SSIM ↑ | PSNR ↑ | LPIPS ↓ | HSS ↑ |
| --- | --- | --- | --- | --- |
| w CGA | **0.6634** | **17.4278** | 0.0999 | **0.9629** |
| w/o CGA | 0.6396 | 17.2440 | **0.0988** | 0.9605 |

## *H. Neuron Instance Segmentation*

To verify whether the pseudo-neuron dataset generated by our method can be effectively applied to downstream tasks, we conduct experiments with two different training strategies using four classical deep learning models (U-Net [1], nnUNet [2], TransUNet [40], and UWTNet [41]).

(1) We use three distinct datasets to train detection models. ① Real: 152 real neuron images [35], ② GAN-only: a dataset comprising 750 coarse pseudo-neurons generated by our method in the first stage, ③ GAN-DM: a dataset comprising 750 fine-tuned pseudo-neurons generated in the second stage (the full pipeline).

(2) We adopt a weakly-supervised (WS) training strategy. Specifically, pseudo-neuron images generated in the first and second stage serve as supplementary samples for the real neuron dataset, denoted as ④ GAN-only-WS and ⑤ GAN-DM-WS, respectively, thereby constructing two expanded training sample sets.

We use the above five datasets to train models to detect neuron centroids, and then use the trained models to predict centroids in 7,200 real neuron images. Based on the detected centroids, we refer to the competitive region growing method described in [35] to perform instance segmentation. The results are systematically evaluated from both quantitative (Table VI) and qualitative (Fig.3) perspectives.

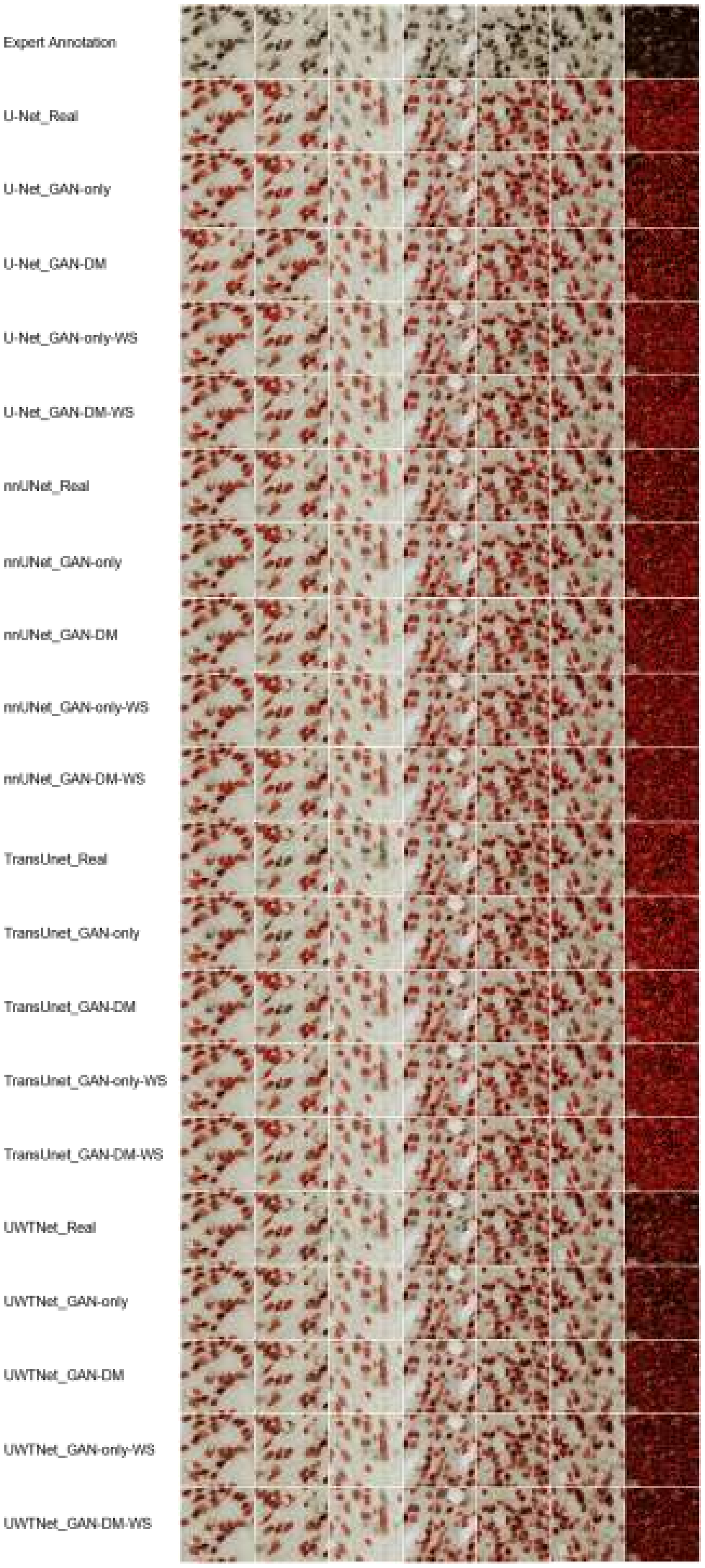

Fig. 3. Instance segmentation results of UNet, nnUNet, TransUNet, and UWTNet on real datasets and pseudo datasets (GAN-only, GAN-DM, GAN-only-WS, GAN-DM-WS). The suffix "-WS" denotes the weakly-supervised training setting. Neuron centroids annotated by experts are marked in red, while those detected by different deep learning models are marked in white. Neuron contours are delineated in red.

Results in Table VI demonstrate that our generated pseudo-neuron images universally enhance segmentation performance, consistently yielding significant gains across different deep learning models and training strategies. Under the U-Net model, models trained on the datasets ②-⑤ achieve comparable or superior performance to the model trained on Real in most regions. For instance, in the caudate region, the model trained on GAN-DM-WS achieves the best F-score of 0.8521; in the hippocampus region, the model trained on GAN-DM-WS reaches 0.7460, outperforming the score of 0.6454 obtained by the model trained on Real. The average F-score of the model trained on GAN-DM-WS is 0.8017, far exceeding the 0.7298 obtained by the model trained on Real. For the nnUNet model, the generated pseudo-neuron datasets exhibit comprehensive superiority. Models trained on all generated pseudo-neuron datasets consistently outperform the Real-trained model across all anatomical regions. The model trained on GAN-DM-WS achieves the optimal average F-score of 0.8928. Regarding TransUNet model, almost all models trained on the generated pseudo-neuron datasets outperform the Real-trained model. For the UWTNet model, the generated pseudo-neuron datasets also deliver consistent performance gains: the GAN-DM-WS trained model achieves an optimal average F-score of 0.8582, outperforming the Real-trained baseline of 0.7925.

TABLE VI
COMPARISON OF INSTANCE SEGMENTATION RESULTS BY APPLYING DIFFERENT DEEP LEARNING MODELS.

| Anatomical regions | U-Net[1] | | | | | nnUNet[2] | | | | |
|---|---|---|---|---|---|---|---|---|---|---|
| | Real | GAN-only | GAN-DM | GAN-only-WS | GAN-DM-WS | Real | GAN-only | GAN-DM | GAN-only-WS | GAN-DM-WS |
| Caudate | 0.7997 | 0.7955 | 0.8261 | 0.8520 | **0.8521** | 0.8499 | 0.8777 | 0.8792 | 0.9012 | **0.9154** |
| Claustrum | 0.7067 | 0.5696 | **0.7988** | 0.7048 | 0.7706 | 0.8093 | 0.8012 | 0.8048 | 0.8709 | **0.8868** |
| Cortex | 0.7743 | 07984 | 0.8364 | 0.8085 | **0.8379** | 0.8253 | 0.8531 | 0.8554 | 0.9007 | **0.9108** |
| Hippocampus | 0.6454 | 0.7182 | 0.6815 | 0.7216 | **0.7460** | 0.7517 | 0.7956 | 0.7941 | 0.8141 | **0.8600** |
| Putamen | 0.7648 | 0.7329 | **0.8688** | 0.7846 | 0.8503 | 0.8811 | 0.8648 | 0.8667 | 0.9167 | **0.9247** |
| Subiculum | 0.8221 | 0.8304 | 0.8542 | 0.8676 | **0.8621** | 0.8731 | 0.8940 | 0.8959 | 0.9270 | **0.9367** |
| Thalamus | 0.7114 | 0.6999 | 0.6975 | 0.7495 | **0.7432** | 0.8182 | 0.8036 | 0.8030 | 0.8556 | **0.8658** |
| Average | 0.7298 | 0.7555 | 0.7766 | 0.7773 | **0.8017** | 0.8076 | 0.8334 | 0.8342 | 0.8709 | **0.8928** |
| Anatomical regions | TransUNet[40] | | | | | UWTNet[41] | | | | |
| | Real | GAN-only | GAN-DM | GAN-only-WS | GAN-DM-WS | Real | GAN-only | GAN-DM | GAN-only-WS | GAN-DM-WS |
| Caudate | 0.7333 | 0.7358 | 0.7534 | **0.8276** | 0.8249 | 0.8561 | 0.8448 | 0.8672 | 0.8895 | **0.8942** |
| Claustrum | 0.6923 | 0.5898 | 0.6073 | 0.7759 | **0.7804** | 0.7338 | 0.7256 | 0.8383 | 0.8184 | **0.8438** |
| Cortex | 0.7269 | 0.7443 | 0.7651 | 0.8416 | **0.8432** | 0.8242 | 0.8437 | 0.8551 | 0.8801 | **0.8837** |
| Hippocampus | 0.6519 | 0.6570 | 0.6829 | 0.7220 | **0.7265** | 0.7384 | 0.7372 | 0.7959 | 0.7951 | **0.8136** |
| Putamen | 0.7147 | 0.7030 | 0.7226 | 0.8478 | **0.8549** | 0.8062 | 0.8417 | 0.8727 | 0.8779 | **0.8833** |
| Subiculum | 0.7549 | 0.7687 | 0.7904 | 0.8431 | **0.8638** | 0.8679 | 0.8659 | 0.8925 | **0.9178** | 0.9176 |
| Thalamus | 0.6119 | 0.6314 | 0.6529 | 0.7270 | **0.7321** | 0.7649 | 0.7417 | 0.8052 | 0.8239 | **0.8263** |
| Average | 0.6943 | 0.7011 | 0.7218 | 0.7928 | **0.7959** | 0.7925 | 0.7985 | 0.8357 | 0.8493 | **0.8582** |

Furthermore, in order to demonstrate the superiority of our method over other image generation methods in subsequent downstream tasks, we selected $StyTr^2$, which has the best SSIM index, as the control method. We conducted experiments using the nnUNet model (Table VII and Fig. 4) and found that $StyTr^2$ performed poorly in detecting the center points of real neurons, misidentifying a large number of neuron centroids. This is because this method is unable to effectively capture the true texture features of neurons.

## *I. Two-Stage Analysis*

This paper presents a two-stage framework that utilizes a GAN and a DM to generate large-scale and diverse pseudo-neuron images with instance-level annotations, thereby addressing data bottleneck in deep leaning-based neuron segmentation. In the first stage, GAN rapidly learns global features through adversarial training, efficiently producing initial coarse pseudo-neuron images. However, due to its inherent focus on global feature matching, GAN has limitations in capturing intricate intra-neuronal details, resulting in relatively coarse pseudo-neuron images. To address this limitation, the second stage employs a DM, which incorporates centroid positions from the content image as conditional guidance. This enables the DM to learn fine-grained morphological features and internal texture distributions throughout the denoising process. However, due to the lack of a dedicated style-aware discriminator in diffusion models, DM cannot effectively supervise and constrain the style consistency of generated neurons, resulting in relatively low style authenticity (as demonstrated by the poor SSIM, PSNR and LPIPS values of StyleID in Table II). Instead, the DM excels at refining details and improving quality based on preliminary coarse images.

TABLE VII
INSTANCE SEGMENTATION RESULTS OBTAINED BY APPLYING NNUNET TRAINED SOLELY ON DATASETS GENERATED BY $STYTR^2$ AND OUR METHOD.

| Anatomical regions | REAL | GAN-only | GAN-DM | $StyTr^2$ |
|---|---|---|---|---|
| Caudate | 0.8499 | 0.8777 | **0.8792** | 0.6567 |
| Claustrum | 0.8093 | 0.8012 | **0.8048** | 0.6560 |
| Cortex | 0.8253 | 0.8531 | **0.8554** | 0.7504 |
| Hippocampus | 0.7517 | **0.7956** | 0.7941 | 0.5452 |
| Putamen | **0.8811** | 0.8648 | 0.8667 | 0.6987 |
| Subiculum | 0.8731 | 0.8940 | **0.8959** | 0.7268 |
| Thalamus | **0.8182** | 0.8036 | 0.8030 | 0.4007 |
| Average | 0.8076 | 0.8334 | **0.8342** | 0.6453 |

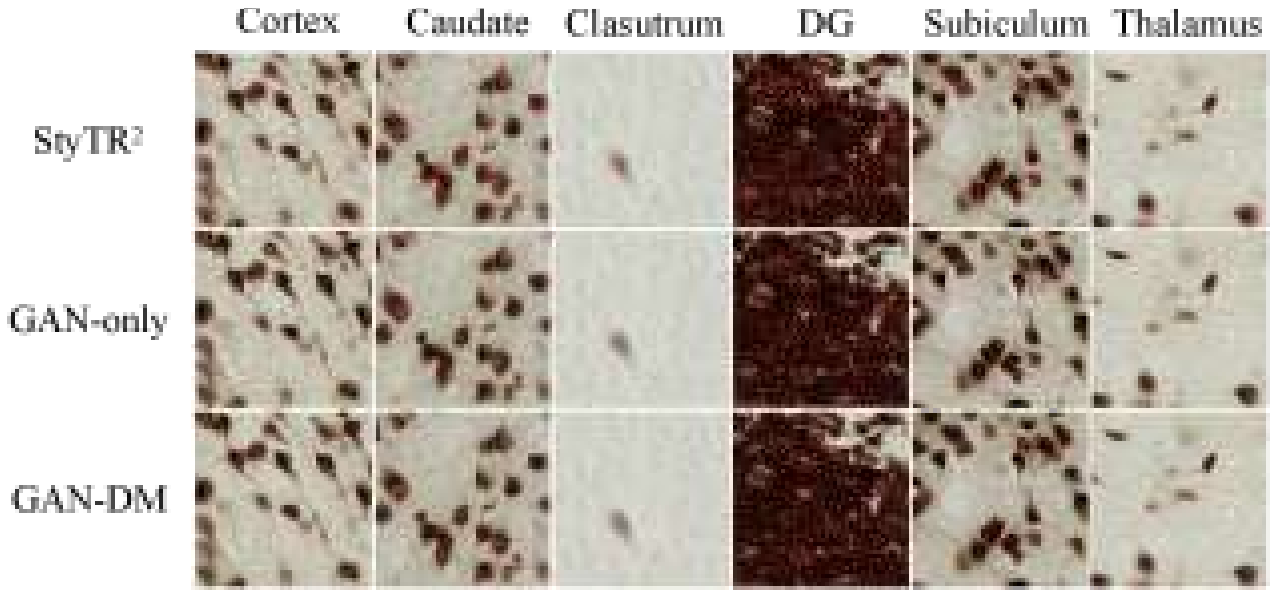

Fig. 4. Neuron instance segmentation results obtained by applying nnUNet on pseudo datasets generated by $StyTr^2$ and our method. Neuron centroids are marked in white and contours are delineated in red.
.

Therefore, designing a two-stage network is necessary. Quantitative experiments have also proven this. In Table VI, for U-Net, nnUNet, TransUNet, and UWTNet, the results obtained in the second stage are significantly improved compared to those obtained in the first stage. Qualitative results shown in Fig. 5 also confirm this conclusion, as the phenomenon of intracellular cavity of neurons generated in the second stage is improved compared to the first stage.

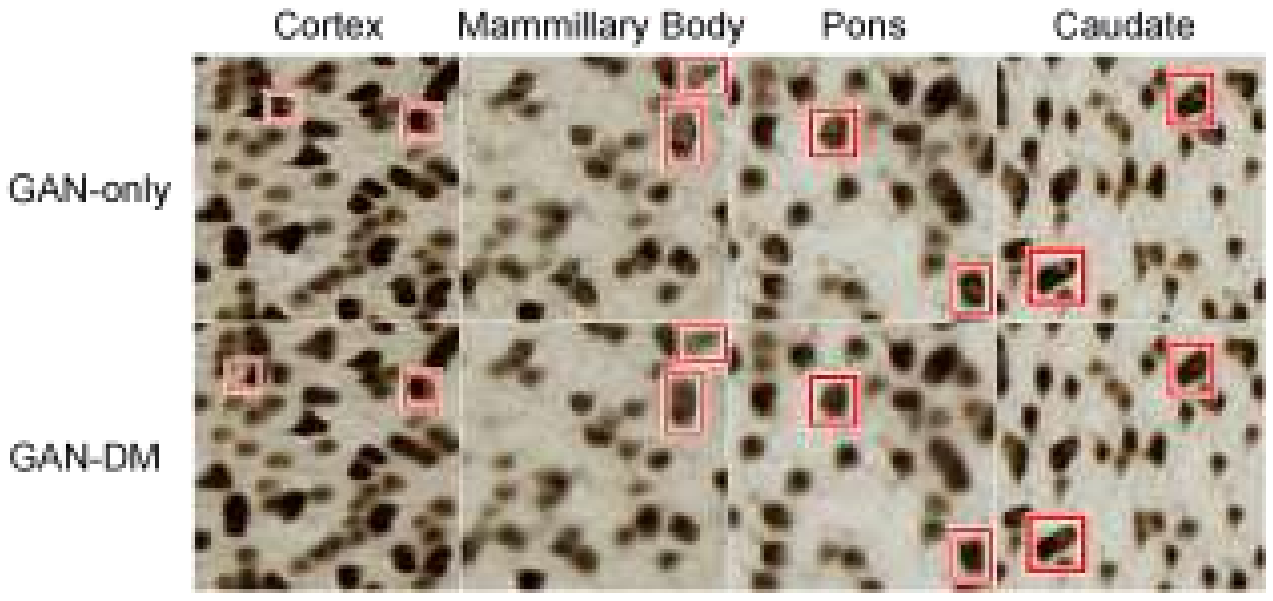

Fig. 5. The neuron images generated by GAN-only and GAN-DM are shown for four regions: cortex, mammillary body, pons, and caudate. Red boxes highlight neurons where intracellular cavities are improved after DM processing.

## V. Discussion

Our two-stage GAN-DM framework shows significant innovation in pseudo-neuron image synthesis for instance segmentation, effectively solving the data bottleneck of scarce instance-annotated datasets. This framework addresses three key challenges in biological image style transfer: the centroid loss function and the centroid preservation module eliminate content leakage, ensuring accurate neuron matching; the style transfer module enriches the morphological diversity of neurons to achieve realistic cross-brain region simulation; the centroid-guided attention module mitigates intracellular cavities and refines fine-grained features. The two-stage design balances the efficiency of GAN global feature learning and the detail refinement ability of diffusion models, and the generated pseudo-neuron dataset significantly improves the performance of mainstream segmentation models in multi-region neuron segmentation, verifying its value in practical neuroscience.

Due to the diversity of neuronal characteristic across different anatomical regions of the brain, the quality of synthetic images varies unevenly across different brain regions, as shown in Fig. 6. The proposed framework struggles to effectively learn representative features in certain anatomical regions with limited neuron density (*e.g.* globus pallidus), extremely low original sample size (*e.g.* only 2 images of habenula in the real neuron dataset) or pale-staining regions (*e.g.* lateral geniculate), leading to limited performance improvement for downstream segmentation models. In these regions, the generated pseudo-neurons exhibit obvious artifacts, including extremely limited neuron diversity, background distortion, and irregular streak textures. These defects degrade the quality of synthetic pseudo-neurons, making them easily distinguishable from real neurons, thereby further weakening the generalization ability of downstream segmentation models, which becomes a key bottleneck restricting the practical application of the framework.

For future work, we will develop a region-adaptive enhancement mechanism for such hard-to-learn regions, exploring adaptive adjustment strategies for the model feature learning and generation process to strengthen weak neuron feature extraction and reconstruction, thus improving the framework performance consistency and universality across all brain regions.

## VI. Conclusion

In this paper, we propose a novel two-stage model based on a GAN and a DM to generate large-scale and diverse pseudo-neuron images with instance-level centroid annotations. Experimental results show that the proposed model can effectively learn the features of real neurons while ensuring a one-to-one correspondence between pseudo-neurons and the synthetic cells. The labeled pseudo-neuron dataset can be used to train neuron detection model benefiting the subsequent tasks such as segmentation, counting and morphological analysis.

## References

[1] O. Ronneberger, P. Fischer, and T. Brox, “U-Net: Convolutional Networks for Biomedical Image Segmentation,” in *Medical Image Computing and Computer-Assisted Intervention – MICCAI 2015*, vol. 9351, N. Navab, J. Hornegger, W. M. Wells, and A. F. Frangi, Eds., in Lecture Notes in Computer Science, vol. 9351. , Cham: Springer International Publishing, 2015, pp. 234–241. doi: 10.1007/978-3-319-24574-4_28.

[2] F. Isensee *et al.*, “nnU-Net: Self-adapting Framework for U-Net-Based Medical Image Segmentation,” *Nat. Methods*, vol. 18, no. 2, pp. 203–211, Feb. 2021.

[3] S. S. Alahmari, D. Goldgof, L. O. Hall, and P. R. Mouton, “A Review of Nuclei Detection and Segmentation on Microscopy Images Using Deep Learning With Applications to Unbiased Stereology Counting,” *IEEE Trans. Neural Netw. Learning Syst.*, vol. 35, no. 6, pp. 7458–7477, Jun. 2024, doi: 10.1109/TNNLS.2022.3213407.

[4] M. Marks *et al.*, “CellSAM: a foundation model for cell segmentation,” *Nat Methods*, vol. 22, no. 12, pp. 2585–2593, Dec. 2025, doi: 10.1038/s41592-025-02879-w.

[5] M. Pang, T. K. Roy, X. Wu, and K. Tan, “CelloType: a unified model for segmentation and classification of tissue images,” *Nat Methods*, vol. 22, no. 2, pp. 348–357, Feb. 2025, doi: 10.1038/s41592-024-02513-1.

[6] L. A. Gatys, A. S. Ecker, and M. Bethge, “Image Style Transfer Using Convolutional Neural Networks,” in *Proc. IEEE/CVF Conf. Comput. Vis. Pattern Recognit. (CVPR)*, Las Vegas, NV, USA, 2016, pp. 2414–2423.

[7] X. Huang and S. Belongie, “Arbitrary Style Transfer in Real-Time with Adaptive Instance Normalization,” in *Proc. IEEE Int. Conf. Comput. Vis. (ICCV)*, Venice, Italy, 2017, pp. 1510–1519.

[8] J. Kim, M. Kim, H. Kang, and K. Lee, “U-GAT-IT: Unsupervised Generative Attentional Networks with Adaptive Layer-Instance Normalization for Image-to-Image Translation,” in *Proc. IEEE/CVF Conf. Comput. Vis. Pattern Recognit. (CVPR)*, Seattle, WA, USA, 2020, pp. 1947–1956.

[9] H. Chen *et al.*, “Artistic Style Transfer with Internal-external Learning and Contrastive Learning”, in *Proc. IEEE/CVF Int. Conf. Comput. Vis. (ICCV)*, Montreal, QC, Canada, 2021, pp. 3860–3869.

[10] Y. Zhang, M. Li, R. Li, K. Jia, and L. Zhang, “Exact Feature Distribution Matching for Arbitrary Style Transfer and Domain Generalization,” in *2022 IEEE/CVF Conference on Computer Vision and Pattern Recognition*

*(CVPR)*, New Orleans, LA, USA: IEEE, Jun. 2022, pp. 8025–8035. doi: 10.1109/CVPR52688.2022.00787.

[11] Y. Deng *et al.*, “$StyTr^2$ : Image Style Transfer with Transformers,” in *2022 IEEE/CVF Conference on Computer Vision and Pattern Recognition (CVPR)*, New Orleans, LA, USA: IEEE, Jun. 2022, pp. 11316–11326. doi: 10.1109/CVPR52688.2022.01104.

[12] L. Wen, C. Gao, and C. Zou, “CAP-VSTNet: Content Affinity Preserved Versatile Style Transfer,” in *2023 IEEE/CVF Conference on Computer Vision and Pattern Recognition (CVPR)*, Vancouver, BC, Canada: IEEE, Jun. 2023, pp. 18300–18309. doi: 10.1109/CVPR52729.2023.01755.

[13] P. Isola, J.-Y. Zhu, T. Zhou, and A. A. Efros, “Image-to-Image Translation with Conditional Adversarial Networks,” in *Proc. IEEE Conf. Comput. Vis. Pattern Recognit. (CVPR)*, Honolulu, HI, USA, 2017, pp. 1125–1134.

[14] J.-Y. Zhu, T. Park, P. Isola, and A. A. Efros, “Unpaired Image-to-Image Translation using Cycle-Consistent Adversarial Networks,” in *Proc. IEEE Int. Conf. Comput. Vis. (ICCV)*, Venice, Italy, 2017, pp. 2242–2251.

[15] S. Liu *et al.*, “AdaAttN: Revisit Attention Mechanism in Arbitrary Neural Style Transfer,” in *Proc. IEEE/CVF Int. Conf. Comput. Vis. (ICCV)*, Montreal, QC, Canada, 2021, pp. 6629–6638.

[16] Z. Wang, L. Zhao, and W. Xing, “StyleDiffusion: Controllable Disentangled Style Transfer via Diffusion Models,” in *Proc. IEEE/CVF Int. Conf. Comput. Vis. (ICCV)*, Paris, France, 2023, pp. 7643–7655.

[17] A. Radford *et al.*, “Learning Transferable Visual Models From Natural Language Supervision”. in *Proc. IEEE/CVF Conf. Comput. Vis. Pattern Recognit. (CVPR)*, Nashville, TN, USA, 2021, pp. 8748–8763.

[18] J. Sohl-Dickstein, E. A. Weiss, N. Maheswaranathan, and S. Ganguli, “Deep Unsupervised Learning using Nonequilibrium Thermodynamics”. *J. Mach. Learn. Res.*, vol. 17, no. 1, pp. 2256–2280, Jan. 2015.

[19] A. Nichol and P. Dhariwal, “Improved Denoising Diffusion Probabilistic Models” in *Proc. IEEE/CVF Conf. Comput. Vis. Pattern Recognit. (CVPR)*, Nashville, TN, USA, 2021, pp. 8162–8171.

[20] J. Ho, A. Jain, and P. Abbeel, “Denoising Diffusion Probabilistic Models,” in *Adv. Neural Inf. Process. Syst.*, vol. 33, Red Hook, NY, USA: Curran Associates, 2020, pp. 6840–6851.

[21] J. Chung, S. Hyun, and J.-P. Heo, “Style Injection in Diffusion: A Training-Free Approach for Adapting Large-Scale Diffusion Models for Style Transfer,” in *Proc. IEEE/CVF Conf. Comput. Vis. Pattern Recognit. (CVPR)*, Seattle, WA, USA, 2024, pp. 8795–8805.

[22] S. Zheng, P. Gao, P. Zhou, and J. Qin, “Puff-Net: Efficient Style Transfer with Pure Content and Style Feature Fusion Network,” in *Proc. IEEE/CVF Conf. Comput. Vis. Pattern Recognit. (CVPR)*, Seattle, WA, USA, 2024, pp. 8059–8068.

[23] H. Liu, L. Wang, Y. Zhang, Z. Yu, and Y. Guo, “SaMam: Style-aware State Space Model for Arbitrary Image Style Transfer” in *Proc. IEEE/CVF Conf. Comput. Vis. Pattern Recognit. (CVPR)*, Nashville, TN, USA, 2025, pp. 28468–28478.

[24] A. Gu and T. Dao, “Mamba: Linear-Time Sequence Modeling with Selective State Spaces,” in *Adv. Neural Inf. Process. Syst.*, vol. 36, Red Hook, NY, USA: Curran Associates, 2024, pp. 41157–41174.

[25] C. Fu *et al.*, “Three Dimensional Fluorescence Microscopy Image Synthesis and Segmentation,” in *Proc. IEEE/CVF Conf. Comput. Vis. Pattern Recognit. Workshops (CVPRW)*, Salt Lake City, UT, USA, 2018, pp. 2302–2308.

[26] H. Wu, N. Souedet, C. Mabillon, C. Jan, C. Clouchoux, and T. Delzescaux, “Adversarial Stain Transfer to Study the Effect of Color Variation on Cell Instance Segmentation,” in *Medical Optical Imaging and Virtual Microscopy Image Analysis*, vol. 13578, Y. Huo et al., Eds. Cham, Switzerland: Springer, 2022, pp. 105–114.

[27] C. Zhan, Y. Lin, G. Wang, H. Wang, and J. Wu, “MedM2G: Unifying Medical Multi-Modal Generation via Cross-Guided Diffusion with Visual Invariant,” in *Proc. IEEE/CVF Conf. Comput. Vis. Pattern Recognit. (CVPR)*, Seattle, WA, USA, 2024, pp. 11502–11512.

[28] Z. You *et al.*, “PseudoNeuronGAN: Unpaired synthetic image to pseudo-neuron image translation for label-free neuron instance segmentation,” *Neurocomputing*, vol. 626, p. 129559, Apr. 2025, doi: 10.1016/j.neucom.2025.129559.

[29] Z. Song *et al.*, “Uni-COAL: A unified framework for cross-modality synthesis and super-resolution of MR images,” *Expert Syst. Appl.*, vol. 270, p. 126241, Apr. 2025.

[30] Z. Zhang, Y. Yu, Y. Chen, X. Yang, and S. Y. Yeo, “MedUnifier: Unifying Vision-and-Language Pre-training on Medical Data with Vision Generation Task using Discrete Visual Representations,” in *Proc. IEEE/CVF Conf. Comput. Vis. Pattern Recognit. (CVPR)*, Nashville, TN, USA, 2025, pp. 29744–29755.

[31] S. Liu and W. Deng, “Very deep convolutional neural network based image classification using small training sample size,” in *Proc. 3rd IAPR Asian Conf. Pattern Recognit. (ACPR)*, Kuala Lumpur, Malaysia, 2015, pp. 730–734.

[32] D. Y. Park and K. H. Lee, “Arbitrary Style Transfer With Style-Attentional Networks,” in *Proc. IEEE/CVF Conf. Comput. Vis. Pattern Recognit. (CVPR)*, Long Beach, CA, USA, 2019, pp. 5873–5881.

[33] Q.-L. Zhang and Y.-B. Yang, “SA-Net: Shuffle Attention for Deep Convolutional Neural Networks,” in *Proc. IEEE Int. Conf. Acoust., Speech Signal Process. (ICASSP)*, Toronto, ON, Canada, 2021, pp. 2235–2239.

[34] Y. Zhao, R. Wu, and H. Dong, “Unpaired Image-to-Image Translation Using Adversarial Consistency Loss,” in *Computer Vision – ECCV 2020*, vol. 12354, A. Vedaldi et al., Eds. Cham, Switzerland: Springer, 2020, pp. 800–815.

[35] Z. You *et al.*, “Macaque Neuron Instance Segmentation only with Point Annotations based on Multiscale Fully Convolutional Regression Neural Network,” *Neural Comput*. Appl. 34 (4) (2022) 2925–2938, https://doi.org/10.1007/s00521-021-06574-7..

[36] J. Korhonen and J. You, “Peak signal-to-noise ratio revisited: Is simple beautiful?,” in *Proc. 4th Int. Workshop Qual. Multimed. Exper. (QoMEX)*, Melbourne, VIC, Australia, 2012, pp. 37–38.

[37] Zhou Wang, A. C. Bovik, H. R. Sheikh, and E. P. Simoncelli, “Image quality assessment: from error visibility to structural similarity,” *IEEE Trans. on Image Process.*, vol. 13, no. 4, pp. 600–612, Apr. 2004, doi: 10.1109/TIP.2003.819861.

[38] R. Zhang, P. Isola, A. A. Efros, E. Shechtman, and O. Wang, “The Unreasonable Effectiveness of Deep Features as a Perceptual Metric,” in *Proc. IEEE/CVF Conf. Comput. Vis. Pattern Recognit. (CVPR)*, Salt Lake City, UT, USA, 2018, pp. 586–595.

[39] M. P. Umugwaneza and B. Zou, “A Novel Similarity Measure using a Normalized Hausdorff Distance for Trademarks Retrieval” *Pattern Recognit. Lett.*, vol. 28, no. 1, pp. 123–131, Jan. 2007.

[40] J. Chen *et al.*, “TransUNet: Transformers Make Strong Encoders for Medical Image Segmentation,” in *Proc. Int. Conf. Med. Image Comput. Comput.-Assisted Interv. (MICCAI)*, Strasbourg, France, 2021, pp. 234–244.

[41] P. Zhang and R. Peng, “UWT-Net: Mining low-frequency feature information for medical image segmentation” in *Proc. Int. Conf. Med. Image Comput. Comput.-Assisted Interv. (MICCAI)*, 2025, pp. 615–624.